\documentclass{article}

\usepackage{PRIMEarxiv}

\usepackage[utf8]{inputenc} 
\usepackage[T1]{fontenc}    
\usepackage{hyperref}       
\usepackage{url}            
\usepackage{booktabs}       
\usepackage{amsfonts}       
\usepackage{nicefrac}       
\usepackage{microtype}      
\usepackage{lipsum}
\usepackage{fancyhdr}       
\usepackage{graphicx}       
\graphicspath{{media/}}     

\usepackage{cite}
\usepackage{amsmath,amssymb,amsfonts}
\usepackage{algorithmic}
\usepackage{graphicx}
\usepackage{textcomp}
\usepackage{xcolor}
\usepackage{booktabs}
\usepackage{multirow}

\title{Event-driven state-adaptive spiking GNNs for sparse temporal graph forecasting
}

\author{
  Zhizhong Tan \\
  School of Computer Science and Engineering \\
  Macau University of Science and Technology \\
  Macau\\
  \texttt{zhizhongtan@163.com} \\
   \And
  Haoran Luo \\
  School of Computer Science and Engineering \\
  University of Electronic Science and Technology of China \\
  Chengdu\\
  \texttt{haoranluo@std.uestc.edu.cn} \\
     \And
  Ningning Zhang \\
  School of Computer Science and Engineering \\
  Macau University of Science and Technology \\
  Macau\\
  \texttt{3240000104@student.must.edu.mo} \\
     \And
  Chengfu Yang* \\
  School of Artificial Intelligence and Big Data \\
  Sichuan University of Arts and Science \\
  Dazhou\\
  \texttt{chengfu\_yang@163.com} \\
     \And
  Min Hu* \\
  School of Artificial Intelligence and Big Data \\
  Sichuan University of Arts and Science \\
  Dazhou\\
  \texttt{mileyhu2026@163.com} \\
}

\begin{document}
\maketitle

\begin{abstract}
Empirical studies in asset pricing indicate that the impact of market events on asset prices propagates along the correlation structure in a discontinuous, pulse-like decaying manner—information intensity diminishes exponentially with graph distance, and the propagation speed shifts dynamically with market regimes. However, existing graph neural networks model information as continuous, smooth diffusion over graphs, which not only contradicts the above empirical regularities but also introduces redundant per-time-step updates during event-sparse intervals. This paper proposes the Event-driven Spiking Heterogeneous Graph Neural Network (ESHGNN), a framework for temporal graph modeling tasks involving multiple relation types and sparse event inputs, with asset pricing as the primary validation scenario. Specifically, the multiple inter-asset correlations are decomposed into three orthogonal dimensions—fundamentals, tail risk, and attention—whose dominance is adaptively modulated by macro-state-driven coordination weights. Node dynamics are constructed using leaky integrate-and-fire (LIF) neurons, where both the time constant and the firing threshold are sensitive to market volatility and exhibit an antagonistic synergy that maintains a bounded signal-to-noise ratio in high-volatility regimes. A state-adaptive graph convolution reweights node structural centrality via spike activation levels, enabling event-driven influence redistribution. Theoretical analysis establishes the model's permutation equivariance, bounded membrane potential, and exponential decay of information diffusion. In empirical evaluations covering complete bull-bear cycles of the CSI-300 and S\&P-500, the proposed method achieves predictive accuracy and portfolio returns superior to baselines, with effective update steps accounting for only 18.7\%.
\end{abstract}

\keywords{Event-driven spiking neural network \and heterogeneous GNN \and state-adaptive propagation \and factor pricing}

\section{Introduction}
In real-world complex systems, external shocks rarely cover the entire network instantaneously; instead, they propagate stepwise along the structure in the form of event pulses, with intensity decaying exponentially with distance. Financial markets are particularly representative—macroeconomic shocks and earnings releases propagate through distinct channels along industrial linkages, risk exposures, and attention pathways \cite{b1}. However, existing graph neural networks treat propagation as smooth diffusion with a fixed kernel, an assumption that is neither economical in temporally sparse graphs (redundant updates at fixed resolution) nor accurate, as it ignores the adaptive variation of propagation speed with system states \cite{b2}.

In asset pricing, this mismatch manifests as threefold limitations. First, information propagates simultaneously along three orthogonal channels—fundamentals, tail risk, and attention—yet most existing methods adopt a single homogeneous graph or preset inter-layer weights as fixed values, lacking adaptive reweighting of channel dominance \cite{b3,b4}. Second, event shocks are inherently discrete pulses; existing dynamic graph networks rely on continuous updates at fixed temporal resolutions, which effectively assumes equal-intensity information injection at every time step, contradicting the actual "event-driven–intermittent quiescence" rhythm \cite{b5,b6}. Third, existing spiking graph networks employ fixed thresholds, leading to spurious firings under high volatility and suppression of valid signals under low volatility, with no mechanism for signal-to-noise ratio antagonism \cite{b7,b8}.

Although dynamic graph learning \cite{b9} and spiking neural networks \cite{b10} have separately attempted to address the above issues, they belong to distinct mathematical frameworks—the former based on graph Laplacian smoothing and the latter on threshold firing in neural dynamics. A naive combination cannot simultaneously couple membrane potential accumulation and firing, heterogeneous edge-weight modulation, and global state feedback within a unified framework. The core motivation of this paper is that the event-driven spiking propagation paradigm can naturally unify these adaptive requirements—membrane potential replaces the fixed smoothing kernel, heterogeneous edge weights multiplicatively modulate spikes, and volatility-sensitive thresholds and time constants exhibit antagonistic synergy.

Based on the above analysis, this paper proposes the Event-driven Spiking Heterogeneous Graph Neural Network (ESHGNN). The method revolves around the following three aspects: (1) Node states are governed by leaky integrate-and-fire (LIF) dynamics, with external event injections serving as excitatory sources for membrane potentials and edge weights acting as multiplicative gates for spike propagation—this renders propagation speed and decay patterns data-driven variables rather than preset constants; (2) The inter-layer coordination weights among the three orthogonal subgraphs are generated by a macro-state vector via Softmax, equivalently achieving dynamic redistribution of each channel's marginal contribution at the propagation topology level; (3) State-adaptive graph convolution reshapes node feature centrality via spike activation levels, such that event-activated nodes receive higher weights in neighborhood normalization, enabling event-driven topological restructuring of the propagation structure.

The main contributions of this paper are as follows:
\begin{itemize}
    \item We generalize LIF dynamics to time-varying heterogeneous graph structures, establishing a unified differential framework for event-driven propagation. This approach replaces the fixed smoothing kernel with the membrane potential equation, deriving exponential decay properties and permutation equivariance of spiking propagation; the framework is extensible to arbitrary sparse temporal graph scenarios.
    \item We propose macro-state-driven inter-layer coordination weights and spike-activation-dependent state-adaptive graph convolution, forming a closed-loop feedback of "macro-state → channel weights → spike propagation → topology revision."
    \item We validate the effectiveness and efficiency of the model in a cross-market, cross-cycle empirical framework. On the CSI-300 and S\&P-500 datasets, ESHGNN achieves superior predictive accuracy and portfolio returns over baselines; effective update steps account for only 18.7\%, achieving a 5.5× speedup over the optimal dynamic baseline STGCN.
\end{itemize}
The remainder of this paper is organized as follows: Section 2 reviews related literature; Section 3 details the methodology and theoretical properties; Section 4 reports experimental settings and results; Section 5 concludes with future directions.

\section{Related Work}
\subsection{Static Factor Models and Homogeneous Graph Networks}

Traditional factor models assume that returns are linearly explained by a small number of common factors with time-invariant exposures \cite{b11}. Subsequent studies have introduced macro-state variables to estimate time-varying loadings \cite{b12} or leveraged deep learning to infer returns \cite{b13}; however, their common premise remains that pricing information originates from predefined global factors, with inter-asset interactions reflected only indirectly through common factor exposures. This premise has been disproven in practice during crisis periods, where factor structures undergo sudden changes and nonlinear co-movements intensify \cite{b14}.

To explicitly model inter-asset interactions, graph neural networks have been introduced into pricing tasks, treating stocks as nodes and industry or return correlations as edges, with neighborhood information aggregated via graph convolution \cite{b15}. Subsequent work has incorporated attention mechanisms \cite{b16} or graph transformers \cite{b17} to enhance representational capacity. Nevertheless, such methods are largely confined to single homogeneous graphs and struggle to distinguish among the three transmission channels—fundamentals, tail risk, and attention. Although some studies have constructed heterogeneous graphs \cite{b18}, the inter-layer coordination weights are predominantly preset as fixed hyperparameters or determined by local node features, without adaptive migration to macro-market conditions such as volatility and liquidity spreads, leaving the model unable to identify the dominant channel under regime shifts. Moreover, existing factor models lack explicit modeling of temporal decay in factor effectiveness, and the application of gating mechanisms in this context remains unexplored.

\subsection{Dynamic and Heterogeneous Graph Neural Networks}

Dynamic graph neural networks (DGNNs) model graph evolution through temporal snapshots or continuous-time dynamics \cite{b19}. Snapshot-based methods operate at fixed temporal resolutions, incurring redundant computation under event sparsity; continuous-time approaches typically model only edge additions and deletions, neglecting continuous evolution of edge weights \cite{b20,b21}. More critically, most DGNNs treat information propagation as continuous smooth diffusion on graphs, with globally constant propagation speed and decay patterns, contradicting the diffusion laws of financial information—accelerated decay during crises and prolonged persistence during tranquil periods \cite{b22,b23}—while information intensity decays exponentially with graph distance rather than being implicitly determined by the network. Heterogeneous graph neural networks (HGNNs) handle multi-relational data via independent projections or attention mechanisms per edge type \cite{b24,b25}, yet inter-layer interactions lack macro-state-driven adaptive coordination. Event-driven approaches \cite{b26} restrict events to structural changes such as edge additions or deletions rather than external market events, still treating propagation as deterministic diffusion without explicit modeling of event-driven mechanisms.

\subsection{Spiking Neural Networks in Temporal Graph Learning}

Spiking neural networks (SNNs), leveraging sparse spike coding and event-driven computation, avoid forward-pass overhead of continuous activations at every time step \cite{b27}, demonstrating significant efficiency in temporal data processing \cite{b28}. Recent integrations of SNNs with GNNs have followed two paths: transforming graph structures into event sequences for SNN input \cite{b29}, or directly incorporating spike firing into graph message passing \cite{b30}. However, existing spiking graph networks are largely confined to static graphs or regularly sampled temporal graphs, suffering from two limitations. First, firing thresholds are fixed and time constants are input-independent, preventing neuronal sensitivity and information retention time from adapting to market volatility \cite{b31}. Second, heterogeneous edge types are not considered, leading to indiscriminate spike diffusion without semantically selective propagation. More fundamentally, simply replacing ReLU with spike firing does not alter the propagation paradigm—node states are still updated at fixed resolution, with spikes merely serving as nonlinear transformations. Although some studies have attempted state-dependent thresholds \cite{b32}, these are based solely on local node states and lack responsiveness to the global market environment.

In summary, existing works along the chain of “factor exposure–graph propagation–spike response” suffer from static, continuous, and rigid assumptions, rendering them incapable of capturing discontinuous, selective, and adaptive propagation of event shocks through heterogeneous relational structures. Specific deficiencies include: the lack of synergy between time-varying factor exposures and temporal gating of factor effectiveness; the absence of explicitly designed exponential decay kernels for propagation; fixed graph convolution normalization factors; and spike firing that lacks sensitivity to global market states.

\section{Methodology}
\begin{figure*}[!htp]
    \centering    \includegraphics[width=0.95\textwidth]{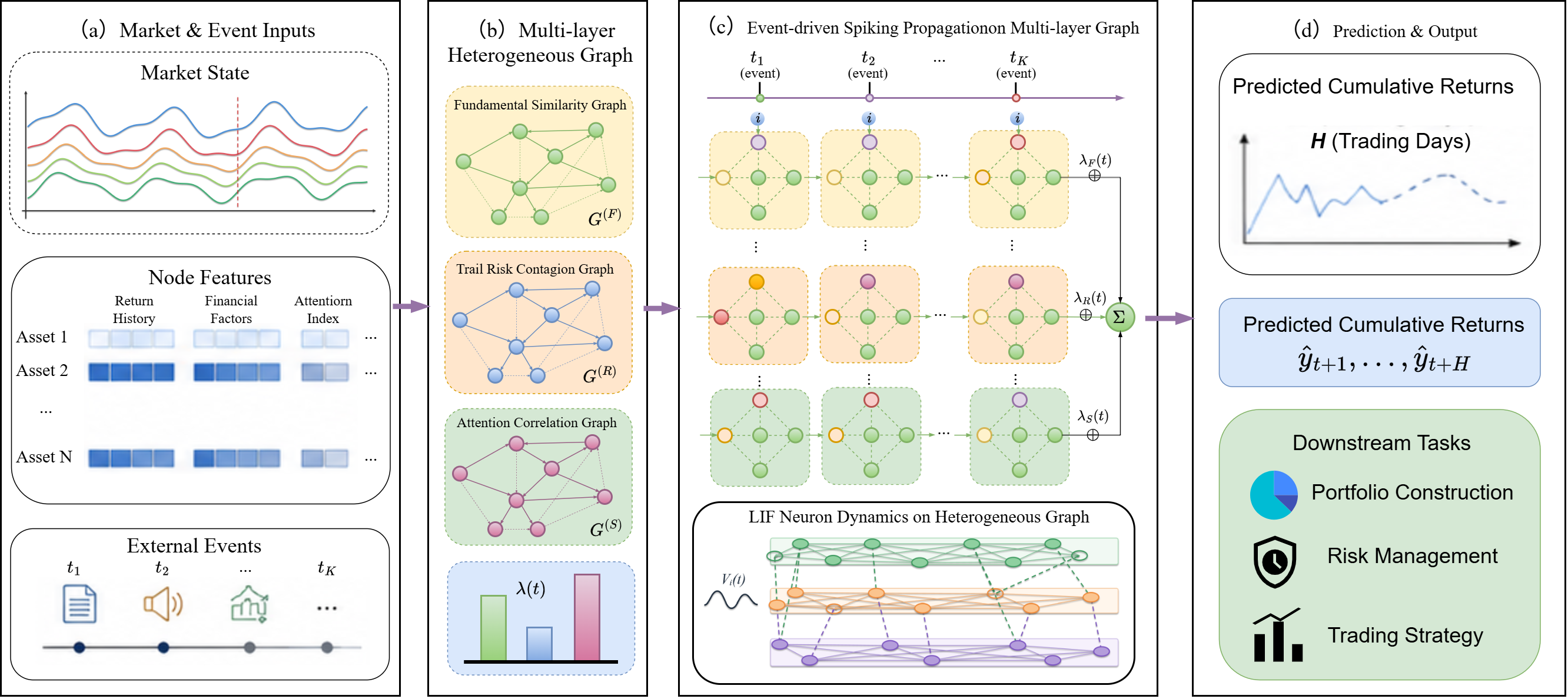}
    \caption{Model architecture diagram.}
    \label{fig:architecture}
\end{figure*}

This section systematically elaborates the ESHGNN framework, as illustrated in Figure \ref{fig:architecture}. The exposition follows the logical thread of “problem formalization → structural modeling → semantic embedding → event propagation → state-dependent prediction.”

\subsection{Problem Formulation} 
Let \(V = \{1, 2, \ldots, N\}\) denote the set of assets. For asset \(i \in V\), the observable information at time \(t\) includes the historical return sequence \(\{r_{i}(s)\}_{s \leq t}\), current cross-sectional financial features \(f_{i}(t) \in \mathbb{R}^{8}\) (covering profitability, growth, leverage, turnover, among other dimensions), and external attention time series \(\{C_{i}(s)\}_{s \leq t}\). The prediction objective is to forecast the cumulative return over the next \(H\) trading days, \(\widehat{r}_{i,t+1:t+H}\), given all available information up to time \(t\).

Information transmission among assets in real markets does not rely on a single channel. Empirical evidence indicates that price shocks diffuse simultaneously along three orthogonal dimensions: fundamental similarity across firms determines long-term valuation anchoring, tail-risk linkages drive asymmetric spillovers of extreme returns, and coordinated shifts in investor attention induce short-term price pressure. The orthogonality of the three channels implies that, for the same event, the propagation speed, decay pattern, and affected counterparts differ fundamentally across channels—for instance, an earnings warning may propagate along the fundamental subgraph over several quarters (due to the persistence of financial characteristics), whereas attention spillovers along the behavioral subgraph may largely dissipate within hours. Therefore, explicitly separating the three types of linkages before information aggregation is a necessary preprocessing step; otherwise, propagation dynamics operating at different scales would become entangled during aggregation.

Accordingly, we construct a three-layer heterogeneous graph tensor \(\mathcal{G}(t) = \{\mathcal{V}, \mathcal{E}_{fund}(t), \mathcal{E}_{risk}(t), \mathcal{E}_{sent}(t)\}\), where all layers share the same node set \(V\), while the edge generation mechanisms differ across layers.

\subsection{Multi-Layer Heterogeneous Relational Structure}
Fundamental association captures structural similarities among firms in their business models and financial characteristics. Due to the persistence of fundamental changes, this subgraph is reconstructed at quarterly intervals. The edge weight between assets \(i\) and \(j\) is defined as:
\begin{equation}\label{eq:1}
\begin{aligned}
    w_{ij}^{\text{fund}} = \sigma\Bigl(&\beta_1(t)\cdot I[\text{Sector}(i)=\text{Sector}(j)] \\
    &+ \beta_2(t)\cdot \frac{\langle f_i, f_j\rangle}{\|\xi_i\|\|\xi_j\|}\Bigr), \\
    &\text{where } \beta_1(t), \beta_2(t)\geq 0
\end{aligned}
\end{equation}
where \(\mathbf{f}_i \in \mathbb{R}^8\) denotes the standardized financial feature vector; \(\mathbb{I}[\cdot]\) is the indicator function; and \(\sigma(\cdot)\) denotes the sigmoid function. The coefficient vector \([\beta_1(t), \beta_2(t)] = \text{MLP}_\beta([\text{VIX}(t), \text{Turnover}(t)], \text{EPU}(t))\), where VIX\((t)\) denotes the market volatility index, Turnover\((t)\) the aggregate market turnover rate, and EPU\((t)\) the economic policy uncertainty index. During periods of high uncertainty, industry-level attributes are amplified, whereas in tranquil periods, firm-specific financials dominate.

Risk contagion captures the asymmetric spillover effects of extreme asset returns. The DCC model is employed to characterize normal-state correlations, and a time-varying SJC-Copula is introduced to estimate upper- and lower-tail dependence coefficients $w_{ij}^{risk}(t) = \eta_{tail} \cdot \tau_{ij,t}^{U} + (1 - \eta_{tail}) \cdot \tau_{ij,t}^{L},\quad\eta_{tail} = 0.35$.
Edge directions are determined by Granger causality tests ($p<0.05$) to trace the directed propagation path of panic sentiment.

Behavioral linkages originate from the coordinated drift of investor attention across assets. An attention index $C_{i,t}$ is constructed as $C_{i,t} = \frac{SI_{i,t} - \mu_{SI}}{\sigma_{SI}} + \eta \cdot Sent_{i,t}$, where $SI_{i,t}$ denotes the search volume index, $Sent_{i,t} \in [-1,1]$ is the sentiment polarity score, $\mu_{SI}$ and $\sigma_{SI}$ are the sample mean. Standard deviation of the search index, and $\eta$ is a sentiment scaling coefficient. Given the nonlinear time lag in attention transmission, the behavioral edge weight is defined via the DTW distance:
\begin{equation}\label{eq:3}
    \begin{aligned}
    w_{ij}^{sent}(t) = \exp\left( - \frac{d_{DTW}(\mathbf{C}_{i},\mathbf{C}_{j})^{2}}{2\sigma^{2}} \right)
    \end{aligned}
\end{equation}
where $d_{DTW}(\cdot, \cdot)$ is the DTW distance, $\mathbf{C}_{i} = \{ C_{i,s}\}_{s = t - T_{w} + 1}^{t}$ is the attention time-series segment of length $T_{w}$, and $\sigma$ is the bandwidth parameter.

Inter-layer coordination is governed by $\lambda(t) = [\lambda_{fund}(t),\lambda_{risk}(t),\lambda_{sent}(t)]^{\top}$, whose generation depends on the market state vector $\mathbf{z}(t)$ (comprising VIX, liquidity spread, speculative sentiment index, etc.):
\begin{equation}\label{eq:4}
    \begin{aligned}
    \lambda_{k}(t) = \frac{\exp\left( \mathbf{u}_{k}^{\top}\mathbf{z}(t) \right)}{\sum_{m \in \{ fund,risk,sent\}} \exp\left( \mathbf{u}_{m}^{\top}\mathbf{z}(t) \right)},\\\quad k \in \{ fund,risk,sent\}
    \end{aligned}
\end{equation}
where $\mathbf{z}(t) \in \mathbb{R}^{p}$ is the market state vector and $\mathbf{u}_{k}$ are learnable mapping parameters. Rather than directly performing a weighted summation over subgraphs, $\lambda(t)$ acts as a gating signal that multiplicatively modulates the message-passing intensity in graph convolutions. This design is equivalent to implementing dynamic updates to factor risk prices at the graph's topological level.

\subsection{Factor Feature Encoder}
The graph structure characterizes the connectivity among assets. In this section, we transform cross-sectional factor exposures into node feature vectors. For each factor \(k\), stocks are ranked by exposure, and the top and bottom \(\lfloor N/5 \rfloor\) stocks are selected to construct long–short portfolios, whose return is given by $r_{k,t}^{FMP} = \frac{1}{|H_{k,t}|}\sum_{i \in H_{k,t}} r_{i,t} - \frac{1}{|L_{k,t}|}\sum_{i \in L_{k,t}} r_{i,t}$, where \(H_{k,t}\) and \(L_{k,t}\) denote the sets of assets in the high- and low-exposure groups, respectively. Given the presence of multicollinearity and lead–lag cross-effects among factors, we adopt a time-varying parameter vector autoregression (TVP-VAR) to extract innovations:
\begin{equation}\label{eq:5}
    \begin{aligned}
    \mathbf{r}_{t}^{FMP} = \boldsymbol{\mu}_{t} + \sum_{p = 1}^{P} \boldsymbol{\Phi}_{p,t} \mathbf{r}_{t - p}^{FMP} + \boldsymbol{\epsilon}_{t},\quad \boldsymbol{\epsilon}_{t} \sim \mathcal{N}(0, \boldsymbol{\Sigma}_{t})
    \end{aligned}
\end{equation}
where \(\boldsymbol{\Phi}_{p,t}\) is the matrix of time-varying coefficients, \(\boldsymbol{\Sigma}_{t}\) is the covariance matrix, and the state evolution of \(\boldsymbol{\mu}_{t}\) and \(\mathrm{vec}(\boldsymbol{\Phi}_{p,t})\) follows a random walk. After Kalman smoothing, the residual vector \(\boldsymbol{\epsilon}_{t}\) is extracted and treated as the conditional innovation of each factor at time \(t\).

Time-varying exposures are estimated via exponentially decayed weighted regression, whose decay form aligns with the empirical regularity that recent co-movements are more predictive:
\begin{equation}\label{eq:6}
    \begin{aligned}
    \beta_{i,k}(t) = \frac{\sum_{\tau = 0}^{T_{w}} \omega_{\tau} \cdot r_{i,t - \tau} \cdot r_{k,t - \tau}^{FMP}}{\sum_{\tau = 0}^{T_{w}} \omega_{\tau} \cdot \left( r_{k,t - \tau}^{FMP} \right)^{2} + \nu},\\\quad \omega_{\tau} = \frac{\exp(-\tau/\xi)}{\sum_{s = 0}^{T_{w}} \exp(-s/\xi)}
    \end{aligned}
\end{equation}
where \(r_{k,t}^{FMP}\) is the return of the long–short portfolio for the \(k\)-th factor as defined in equation (\ref{eq:5}). As factor timeliness may decay—certain factors may temporarily become ineffective under specific macroeconomic environments—we introduce a gating network for soft selection:
\begin{equation}\label{eq:7}
    \begin{aligned}
    d_{k}(t) = \mathrm{sigmoid}\left(a_{k} \cdot IC_{k}(t - 1) + b_{k} \cdot \mathrm{rank}_{k}(t) + c_{k}\right)
    \end{aligned}
\end{equation}
where \(IC_{k}(t - 1)\) is the information coefficient of factor \(k\) in the previous period, and \(\mathrm{rank}_{k}(t)\) is its cross-sectional performance ranking at the current time. Finally, from equations (\ref{eq:6}) and (\ref{eq:7}), the initial node feature is obtained as:
\begin{equation}\label{eq:8}
    \begin{aligned}
    \mathbf{x}_{i}(t) = \boldsymbol{\beta}_{i}(t) \odot \mathbf{d}(t) \in \mathbb{R}^{K}, \quad \mathbf{h}_{i}^{(0)}(t) = \mathbf{x}_{i}(t)
    \end{aligned}
\end{equation}
where \(\odot\) denotes element-wise multiplication.

\subsection{Spike Propagation and Node State Update}
The impact of market microstructure events does not diffuse instantaneously and uniformly, but rather propagates progressively along the multi-layer graph structure. We model this process as spiking neural dynamics on a heterogeneous graph.

The event injection current characterizes the gradual progression of information from perception to digestion and then to decay:
\begin{equation}\label{eq:9}
    \begin{aligned}
    I_{i}^{ext}(\tau) = \sum_{j : i_{j} = i} I_{j} \cdot \exp\left( - \frac{(\tau - \tau_{j})^{2}}{2\sigma_{i}^{2}} \right) \cdot \mathbb{I}\left[|\tau - \tau_{j}| < T_{e}\right]
    \end{aligned}
\end{equation}
The parameter \(\sigma_{i}\) is set according to the average daily turnover of asset \(i\), such that information decays faster for highly liquid assets (smaller \(\sigma_{i}\)).

The membrane potential of each node follows LIF dynamics, receiving both spike transmissions from neighbors and external event injections. From equation (\ref{eq:9}), we have $\frac{dV_{i}(\tau)}{d\tau} = - \frac{1}{\tau_{m}(\tau)}(V_{i}(\tau) - V_{rest}) + \sum_{k \in \{fund,risk,sent\}} \sum_{j \in \mathcal{N}_{k}(i)} w_{ij}^{(k)}(\tau) \cdot S_{j}(\tau - \delta_{ij}) + I_{i}^{ext}(\tau)
$, where \(\tau_{m}(\tau)\) is the instantaneous time constant (equation (\ref{eq:11})), \(V_{rest}\) is the resting potential, \(\mathcal{N}_{k}(i)\) is the set of neighbors of node \(i\) in the \(k\)-th subgraph, \(S_{j}(\tau)\) is the spike intensity of node \(j\) at time \(\tau\), and \(\delta_{ij}\) is the propagation delay along edge \(j \rightarrow i\), estimated from the peak position of the cross-correlation function.

Both the time constant and the firing threshold are sensitive to market volatility, forming an antagonistic synergy:
\begin{equation}\label{eq:11}
    \begin{aligned}
    \tau_{m}(\tau) = \tau_{base} \cdot \exp\left( - \gamma \cdot \sigma(\tau) \right),\\ \quad \theta_{high}(\tau) = \theta_{0} \cdot (1 + \rho \cdot VIX(\tau) / \overline{VIX})
    \end{aligned}
\end{equation}
A reduced \(\tau_{m}\) accelerates information absorption, while an elevated \(\theta\) suppresses noise-induced misclassification, jointly maintaining a bounded signal-to-noise ratio.

A graded spike generation mechanism outputs three intensity levels:
\begin{equation}\label{eq:12}
    \begin{aligned}
    S_{i}(\tau) = \begin{cases}
    2, & V_{i}(\tau) \geq \theta_{high}(\tau) \\
    1, & \theta_{low}(\tau) \leq V_{i}(\tau) < \theta_{high}(\tau) \\
    0, & V_{i}(\tau) < \theta_{low}(\tau)
    \end{cases}
    \end{aligned}
\end{equation}
where \(\theta_{low}(\tau) = 0.5 \cdot \theta_{high}(\tau)\).

The signal-to-noise ratio remains bounded under the condition \(\gamma \approx \rho / \bar{\sigma}\), satisfying $SNR(\tau) \propto \frac{\tau_{m}(\tau) \cdot I_{signal}}{\theta_{high}(\tau) \cdot \sigma(\tau)}$. Upon completion of the spike propagation simulation, the node activation level is defined from equation (\ref{eq:12}) as:
\begin{equation}\label{eq:13}
    \begin{aligned}
    \zeta_{i}(t) = \alpha \cdot \sum_{\tau} S_{i}(\tau) - \beta \cdot CV_{ISI,i}
    \end{aligned}
\end{equation}
where the first term is the cumulative spike intensity, and the second term is the coefficient of variation (CV) of inter-spike intervals, which penalizes irregular spike bursts induced by random noise. The coefficients \(\alpha\) and \(\beta\) are weighting factors.

Based on the adjacency matrices (equations (\ref{eq:1})–(\ref{eq:3})), the eigenvector centrality is computed as $A^{(k)}(t) \cdot c^{(k)}(t) = \rho^{(k)}(t) \cdot c^{(k)}(t), \quad \sum_{i} C_{i}^{eig,(k)}(t) = 1$, where \(\rho^{(k)}(t)\) is the spectral radius (i.e., the largest eigenvalue) of \(A^{(k)}(t)\), and \(c^{(k)}(t)\) is the corresponding principal eigenvector, normalized so that its components sum to one. For the directed risk graph, the right eigenvector is adopted to measure the ability of each node to propagate information outward along directed edges.

From equation (\ref{eq:13}), the event-aware dynamic centrality integrates long-term structural importance with short-term activation:
\begin{equation}\label{eq:14}
    \begin{aligned}
    \widetilde{C}_{i}^{eig,(k)}(t) = C_{i}^{eig,(k)}(t) \cdot (1 + \zeta_{i}(t))
    \end{aligned}
\end{equation}
This modification grants event-activated nodes higher relative weights in graph convolution normalization, thereby achieving redistribution of influence.

\subsection{Graph Spatio-Temporal Collaborative Pricing Network}
In the state-adaptive graph convolution layer, the candidate message strength is jointly generated by the sender, receiver, global state, and activation levels:
\begin{equation}\label{eq:15}
\begin{aligned}
    \mathbf{m}_{j \rightarrow i}^{(k,l)}(t) = \mathrm{softplus}\Bigl(
    &\mathrm{MLP}^{(l)}\bigl(\mathbf{h}_{j}^{(l-1)}, \mathbf{h}_{i}^{(l-1)}, \mathbf{z}(t), \\
    &\mathbf{W}_{send}^{(l)}\zeta_{j}(t), \mathbf{W}_{recv}^{(l)}\zeta_{i}(t)\bigr)\Bigr)
\end{aligned}
\end{equation}
where \(\mathbf{z}(t)\) is the global market state vector, \(\zeta_{j}(t)\) and \(\zeta_{i}(t)\) are node activation levels, and \(\mathbf{W}{send}^{(l)}\) and \(\mathbf{W}{recv}^{(l)}\) are learnable projection vectors that map the scalar activation values into a latent space aligned with node features. Explicitly distinguishing the activation levels of sender and receiver enables the network to identify two propagation modes: “unidirectional spillover” and “resonant reinforcement.”

Integrating equations (\ref{eq:4}), (\ref{eq:14}), and (\ref{eq:15}), message aggregation and state updating are formulated as:
\begin{equation}\label{eq:16}
\begin{aligned}
    \mathbf{h}_{i}^{(l)} = \mathrm{ReLU}\Bigl(
    &\mathbf{W}^{(l)} \sum_{k \in \{\text{fund},\text{risk},\text{sent}\}} \lambda_{k}(t) \\
    &\cdot \sum_{j \in \mathcal{N}_{k}(i)} \alpha_{ij}^{(k,l)} \mathbf{h}_{j}^{(l-1)} \Bigr), \\
    \alpha_{ij}^{(k,l)} ={}&
    \frac{\widetilde{C}_{j}^{eig,(k)}(t)\,\widetilde{m}_{j \rightarrow i}^{(k,l)}(t)}
    {\displaystyle\sum_{v \in \mathcal{N}_{k}(i)}
     \widetilde{C}_{v}^{eig,(k)}(t)\,\widetilde{m}_{v \rightarrow i}^{(k,l)}(t) + \epsilon}
\end{aligned}
\end{equation}
where \(\epsilon = 10^{-6}\) is a constant for numerical stability, and \(\mathbf{W}^{(l)}\) is a learnable feature transformation matrix. The adaptive normalization denominator combines event-aware centrality and message strength, enabling the proportion of information absorbed by each node from its neighborhood to dynamically shift with market conditions. In extremely sparse event scenarios, the operation degenerates to \(1/|\mathcal{N}{k}(i)|\), reverting to a uniform propagation prior.

From equation (\ref{eq:16}), temporal modeling employs a GRU to capture the autocorrelation and mean-reversion characteristics of returns:
\begin{equation}\label{eq:17}
    \begin{aligned}
    \mathbf{H}_{time}(t) = \mathrm{GRU}(\mathbf{H}(t), \mathbf{H}_{time}(t-1))
    \end{aligned}
\end{equation}

From equation (\ref{eq:17}), the primary task is to predict the cumulative return over the next \(H\) days:
\begin{equation}\label{eq:18}
    \begin{aligned}
    \widehat{r}_{i,t+1:t+H} = \mathbf{w}{r}^{\top} \mathbf{H}_{time,i}(t) + b_{r}
    \end{aligned}
\end{equation}
From equations (\ref{eq:5}) and (\ref{eq:18}), the pricing deviation in the auxiliary task is $\alpha_{i}(t) = \widehat{r}_{i,t+1:t+H} - \sum_{k=1}^{K} \widehat{\beta}_{i,k}(t) \cdot \mathbb{E}[r_{k,t}^{FMP}]_{t+1:t+H}$. The auxiliary task imposes structured regularization, guiding the model to focus on the pricing deviations that cannot be explained by the factor model.

The complexity of LIF simulation is \(O(T_{s} \cdot \sum_{k} E_{k})\), message passing is \(O(L \cdot \sum_{k} E_{k} \cdot D^{2})\), and GRU updating is \(O(N \cdot D^{2})\). Owing to spike sparsity, only approximately 18.7\% of the \(T_{s}\) steps are effective. The space complexity is \(O(N \cdot D + \sum_{k} |\mathcal{E}_{k}|)\).

\section{Experiments}
This section presents a systematic experimental evaluation of the proposed model on two real-world financial heterogeneous graph datasets from the A-share and U.S. equity markets. The empirical validation is organized along three dimensions: predictive accuracy, cross-market generalization across the A-share and U.S. markets, and the effectiveness of core architectural components. The subsequent subsections report experimental results on cross-sectional return prediction, portfolio performance backtesting, ablation analysis, and mechanistic validation, respectively.

\subsection{Experimental Setups}
\subsubsection{Datasets}
To evaluate model generalizability and market adaptability, we construct two datasets covering complete bull-bear cycles. For CSI-300, we select constituents of the CSI 300 index over the period from January 2015 to December 2025 (11 years in total), encompassing the 2015 market crash, the 2018 bear market, the 2020 COVID-19 shock, the 2022 downturn, and the 2024–2025 recovery. Daily trading and quarterly financial data are sourced from Wind; public sentiment and attention data are obtained from East Money Stock Forum and Baidu Search Index, subsequently cleaned to generate daily sentiment and attention indicators. For the S\&P 500, we select constituents of the S\&P 500 index over the period from January 2010 to December 2025 (16 years in total), covering the prolonged bull market, the 2020 circuit-breaker events, and the 2022 inflation and interest-rate shocks. Data are sourced from CRSP (daily trading and returns), Compustat (quarterly financials), Thomson Reuters news feeds (events and sentiment), and Google Trends (attention proxies). Both datasets are partitioned into training (2015–2021/2010–2019), validation (2022–2023/2020–2021), and test (2024–2025/2022–2025) sets following a 6:2:2 ratio, ensuring that the test sets contain extreme volatility periods unseen during model training.

\subsubsection{Baselines}
Baseline models are categorized into three groups. Traditional factor models include FF-5 \cite{b1} and FF-5$+$Momentum \cite{b33}, serving as lower-bound benchmarks for pricing performance. Static graph neural networks comprise GCN \cite{b34}, GAT \cite{b35}, and GraphSAGE \cite{b36}, employing fixed industry-relation graphs to validate the necessity of incorporating graph structures. Dynamic and temporal graph neural networks include ARMD \cite{b37}, TGAT \cite{b38}, and STGCN \cite{b39}, used to contrast continuous-time update paradigms with our event-driven paradigm. Spiking graph neural network variants include SpikeGCN (replacing LIF with fixed-threshold spiking while retaining the heterogeneous graph structure) and Event-GCN (adopting our event encoding with standard GCN propagation), designed to quantify the individual contributions of spiking dynamics and graph propagation, respectively.

\subsubsection{Implementation Details}

The proposed ESHGNN model is implemented using PyTorch 2.1.0 and PyTorch Geometric 2.4.0, running under CUDA 12.1. The LIF dynamics in the spiking neural network are discretized with a 1-minute step size, and the simulation window per trading day is set to (T = 240) steps. The model backbone consists of two graph convolutional layers cascaded with one gated recurrent unit (GRU) layer, with hidden dimensions set to 64 and 32, respectively, totaling approximately \(2.1 \times 10^5\) trainable parameters. Node features are normalized via layer normalization before network input.

The optimizer is AdamW with an initial learning rate of \(1 \times 10^{-3}\), decayed to \(1 \times 10^{-5}\) via a cosine annealing schedule. The batch size is fixed at 64. Training is conducted for a maximum of 200 epochs with early stopping and a patience of 20 rounds, monitored by mean absolute error (MAE) on the validation set. In data preprocessing, missing financial features are forward-filled, and subsequently Z-score normalized over a rolling window of 252 trading days. The event-driven signal strength is computed as \(I_i(t) = \text{sentiment}_i(t) \cdot \text{importance}_i(t)\). For graph construction, the fundamental subgraph retains edges with financial-feature cosine similarity exceeding 0.65; the behavioral subgraph retains edges with DTW distance below 0.30; and the risk subgraph retains directed edges with Granger causality \(p < 0.05\). All experiments are conducted on a single NVIDIA 4080 GPU. To mitigate stochastic effects, random seeds are fixed to the set \(\{42, 1234, 5678, 91011, 121314\}\), and each configuration is independently repeated five times, with results reported as “mean \(\pm\) standard deviation.” During inference, Monte Carlo Dropout (dropout rate \(p = 0.1\)) is enabled, and prediction variance is estimated through \(S = 50\) stochastic forward passes.

\subsection{Experimental Results}

\subsubsection{Performance Comparison}
\begin{figure*}[!htp]
    \centering
    \includegraphics[width=0.95\textwidth]{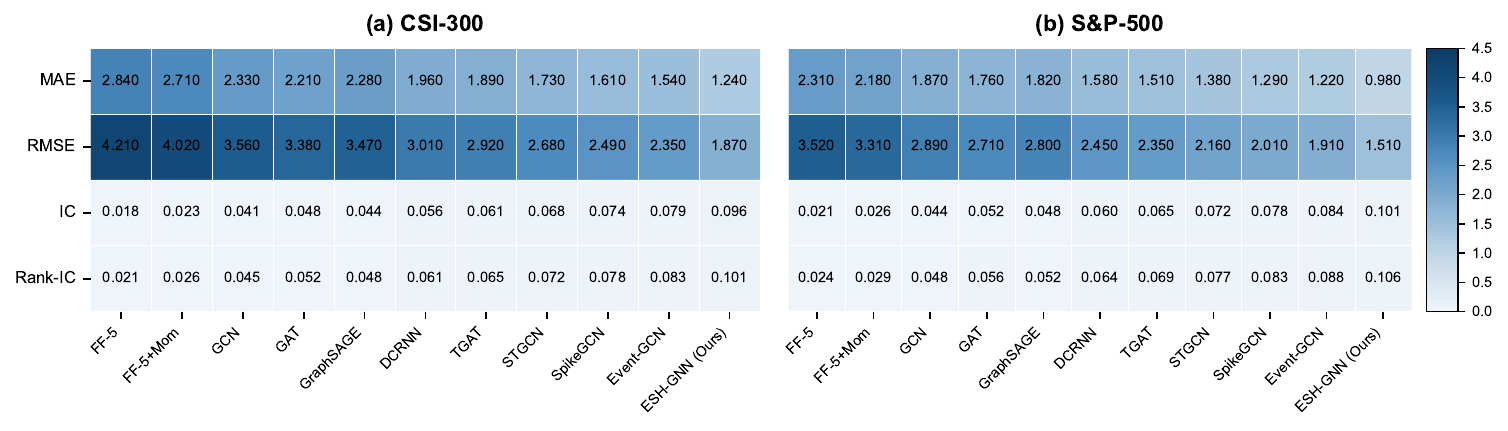}
    \caption{Predictive performance comparison of all models on the CSI-300 and S\&P-500 test sets.}
    \label{fig:performance}
    \vspace{-1.0em}
\end{figure*}

We evaluate all models on the CSI-300 and S\&P-500 test sets (Figure \ref{fig:performance}). ESH-GNN achieves consistent superiority across all metrics on both markets. On CSI-300, compared to the best static baseline GAT, MAE and RMSE are reduced by 43.9\% and 44.7\%, respectively; compared to the best dynamic baseline STGCN, the reductions are 28.3\% and 30.2\%. Its Rank-IC reaches 0.101, significantly outperforming STGCN's 0.072 (\(p<0.001\)). On the U.S. market, ESH-GNN attains an MAE of 0.0098, the only model below 1\%, whereas the traditional FF-5 achieves an MAE as high as \(2.84\times10^{-2}\), suggesting that linear factor structures inadequately capture the nonlinear dependencies and tail-risk propagation in contemporary markets.

\subsection{Portfolio Backtesting}
On each trading day, using prior-day closing information, we predict each stock's cumulative return over the next five days. Stocks are sorted by predictions, and the top and bottom 20\% are equally weighted to form long and short portfolios, rebalanced daily with a one-way transaction cost of 10 basis points (Table \ref{tab:portfolio}). Annualized excess returns (ER) are computed against value-weighted market indices. The Sharpe ratio (SR) is calculated as the annualized daily excess return divided by the product of the standard deviation and \(\sqrt{252}\), with risk-free rates being the 1-year government bond yield for A-shares and the 3-month T-bill for the U.S. market. Maximum drawdown (DD) is the largest peak-to-trough decline in net value, and win rate (WR) is the proportion of trading days with positive excess returns. Results are reported as mean \(\pm\) standard deviation over five random initializations. The CSI-300 test period spans 446 trading days, and the S\&P-500 spans 1,002 trading days.

On CSI-300, ESHGNN achieves an annualized excess return of 21.74\%, a 42.9\% improvement over STGCN (15.21\%), with a Sharpe ratio of 2.34, the highest among all models. The improvement in risk-adjusted returns (Sharpe +43\%) substantially exceeds that in predictive accuracy (MAE \(-28\%\)), suggesting that errors concentrate on low-confidence samples. During the week of May 2025, when the A-share market declined by 6.2\%, ESHGNN experienced a drawdown of 1.8\%, compared to 4.5\% for STGCN. Over the four-year S\&P 500 test period, ESHGNN attains a Sharpe ratio of 2.01, ahead of STGCN's 1.58, with a maximum drawdown of \(-6.1\%\), merely one-quarter of the market's concurrent \(-24.3\%\).
\begin{table*}[t]
\centering
\caption{Portfolio performance metrics of each model on the CSI-300 and S\&P-500 test sets.}
\label{tab:portfolio}
\footnotesize
\setlength{\tabcolsep}{0.1pt}
\begin{tabular}{lcccccccc}
\toprule
\multirow{2}{*}{Model} & \multicolumn{4}{c}{CSI-300} & \multicolumn{4}{c}{S\&P-500} \\
\cmidrule(lr){2-5} \cmidrule(lr){6-9}
 & ER. (\%) & SR & DD (\%) & WR (\%) & ER. (\%) & SR & DD (\%) & WR (\%) \\
\midrule
FF-5 & $4.52 \pm 1.23$ & $0.63 \pm 0.15$ & $-18.4$ & $51.2$ & $3.87 \pm 1.05$ & $0.72 \pm 0.14$ & $-16.2$ & $52.8$  \\
GCN & $9.87 \pm 1.56$ & $1.24 \pm 0.18$ & $-14.2$ & $56.8$ & $7.92 \pm 1.38$ & $1.18 \pm 0.17$ & $-12.5$ & $57.3$ \\
GAT & $11.34 \pm 1.68$ & $1.41 \pm 0.19$ & $-13.1$ & $58.5$  & $9.45 \pm 1.52$ & $1.35 \pm 0.19$ & $-11.3$ & $59.6$ \\
STGCN & $15.21 \pm 1.92$ & $1.76 \pm 0.22$ & $-11.8$ & $62.3$ & $12.68 \pm 1.74$ & $1.58 \pm 0.21$ & $-10.1$ & $63.1$ \\
SpikeGCN & $17.56 \pm 2.10$ & $2.01 \pm 0.24$ & $-9.5$ & $65.7$  & $14.22 \pm 1.88$ & $1.76 \pm 0.23$ & $-8.2$ & $66.4$ \\
Event-GCN & $18.83 \pm 2.18$ & $2.14 \pm 0.25$ & $-8.8$ & $67.1$  & $15.37 \pm 1.95$ & $1.85 \pm 0.24$ & $-7.6$ & $68.2$ \\
Ours & $\mathbf{21.74 \pm 2.35}$ & $\mathbf{2.34 \pm 0.27}$ & $\mathbf{-7.2}$ & $\mathbf{70.4}$ & $\mathbf{16.83 \pm 2.01}$ & $\mathbf{2.01 \pm 0.26}$ & $\mathbf{-6.1}$ & $\mathbf{71.5}$ \\
\bottomrule
\end{tabular}
\end{table*}

\subsection{Ablation Study}
\begin{figure*}[!htp]
    \centering    \includegraphics[width=0.95\textwidth]{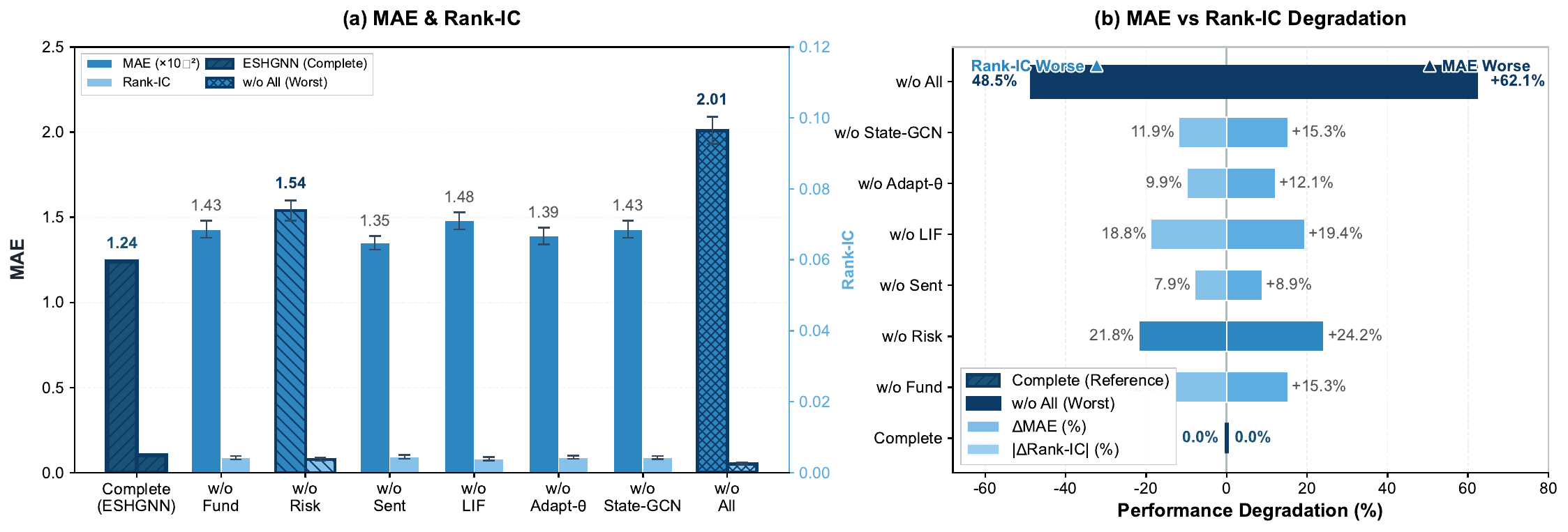}
    \caption{Performance degradation analysis of ESHGNN variants on the CSI-300 test set.}
    \label{fig:degradation}
\end{figure*}

We evaluate seven variants of ESH-GNN on the CSI-300 test set (Figure \ref{fig:degradation}). The full model achieves an MAE of \(1.24\times10^{-2}\) and a Rank-IC of 0.101. All variants differ significantly from the full model under paired \(t\)-tests (\(p<0.05\)).

Removing the risk subgraph causes the most severe degradation (MAE \(+24.2\%\)), indicating that tail-risk connections play a primary role in pricing information transmission. Removing LIF dynamics (MAE \(+19.4\%\)) demonstrates that event-driven spike propagation is essential for characterizing information decay and time lags. Removing State-GCN (MAE \(+15.3\%\)) shows that the state-dependent mechanism effectively distinguishes “unidirectional spillover” from “resonant reinforcement.” Removing the sentiment subgraph has the smallest negative impact (MAE \(+8.9\%\)), yet this increases to (+17.4\%) during earnings seasons in isolation. Removing all three components simultaneously (w/o All) elevates MAE by 62.1\%, revealing substantial synergistic gains among components rather than simple additive effects.

\begin{figure*}[!htp]
    \centering    \includegraphics[width=0.95\textwidth]{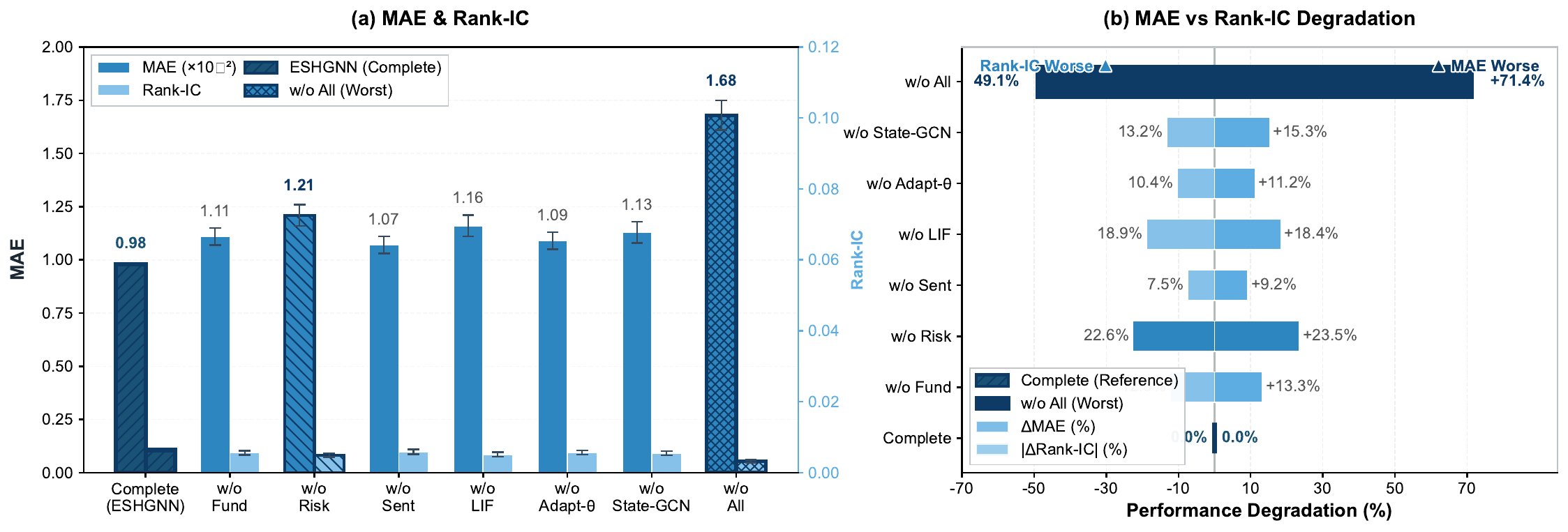}
    \caption{Performance degradation analysis of ESH-GNN variants on the S\&P-500 test set.}
    \label{fig:degradationsp}
\end{figure*}

We repeat the ablation experiments on the S\&P-500 test set (approximately 499,000 node-day samples) to evaluate the individual contributions of each core module in the U.S. market, with results presented in Figure \ref{fig:degradationsp}. The ablation outcomes are largely consistent with those on CSI-300 (Figure \ref{fig:degradation}), indicating that the effectiveness of the core modules is robust across market structures. Removing the risk contagion subgraph (w/o Risk) induces the most severe performance degradation (MAE +23.5\%), slightly higher than that on the A-share market (+24.2\%), further corroborating that tail-risk connectivity serves as a cross-market central channel for pricing information transmission, particularly in the context of inflationary shocks and rate-hike cycles during the U.S. test period (2022–2025). Removing LIF dynamics (w/o LIF) leads to an MAE increase of 18.4\%, ranking second, suggesting that the event-driven discontinuous propagation mechanism is equally critical in the high-frequency noisy environment of the U.S. market. Removing all core components simultaneously (w/o All) elevates MAE by 71.4\%, exceeding the 62.1\% observed on the A-share market, indicating that the synergistic gains among modules are more pronounced in the more information-efficient U.S. market. Removing the sentiment subgraph (w/o Sent) yields the smallest negative impact (MAE +9.2\%), yet its absolute effect is slightly larger than that on the A-share market (+8.9\%), potentially attributable to higher retail investor attention and social media information flow intensity in the U.S. market. All differences between variants and the full model are statistically significant under paired \(t\)-tests (\(p<0.01\)).

\subsubsection{Inter-layer Weight Analysis}
Three representative periods are selected from the CSI-300 market: (a) a calm period (2023-04-01 to 2023-06-30, 61 trading days), during which the VIX-China averaged 18.2, below its historical mean of 21.5, with a mean daily amplitude of 1.2\%; (b) a crisis period (2024-02-01 to 2024-02-29, 18 trading days), during which the CSI-300 declined by 6.8\% amid snowball product knock-ins and quantitative unwinding, the VIX-China surged by 62\%, and the average daily turnover rose to 1.8\% (compared to a three-month prior average of 1.1\%); and © a recovery period (2024-10-01 to 2024-12-31, 62 trading days), during which a series of policy measures were announced, the index rebounded by 9.2\%, and the mean daily amplitude narrowed to 0.9\%. The inter-layer weights \(\lambda(t)\) are generated daily via Softmax, yielding 141 sample points in total.

\begin{figure}[!htp]
    \centering    \includegraphics[width=0.45\textwidth]{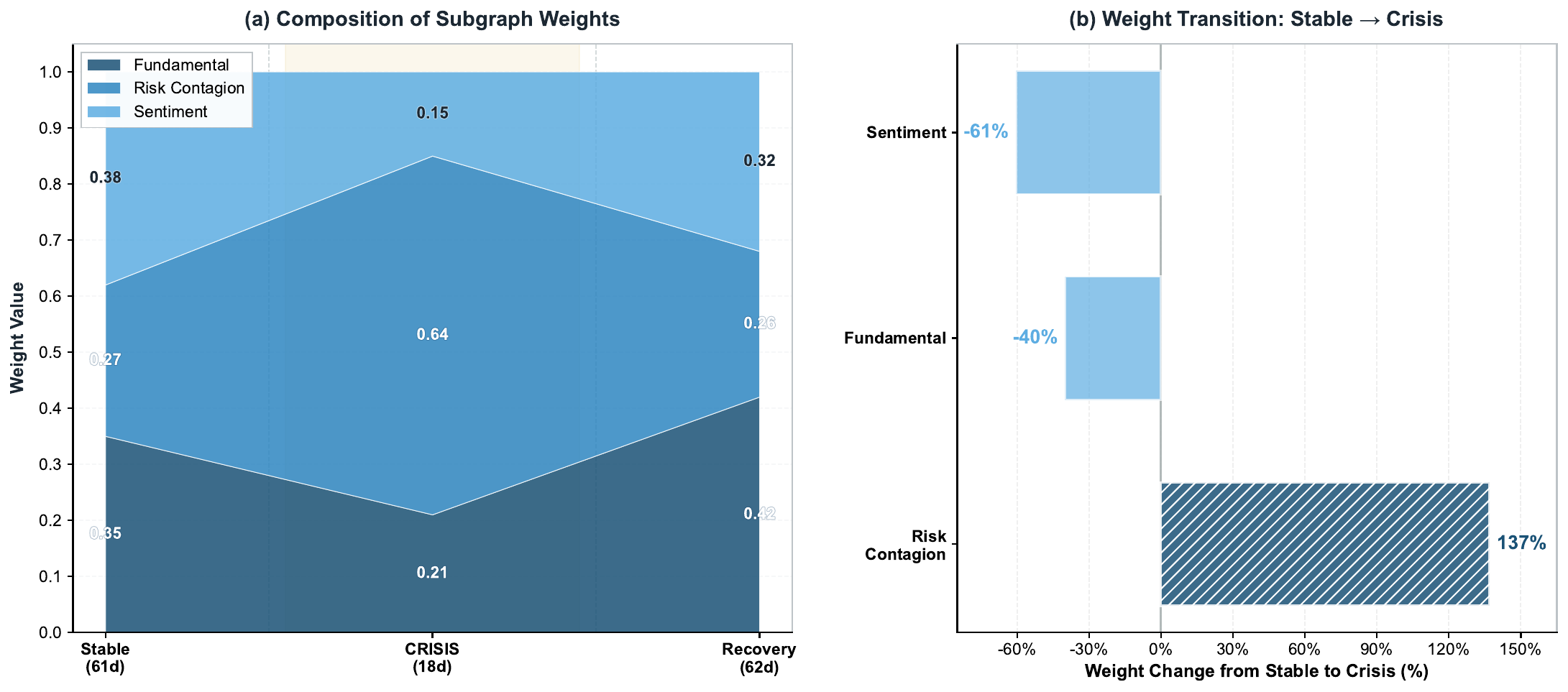}
    \caption{ Distribution of three-layer subgraph coordination weights across different market states (CSI-300).}
    \label{fig:CSIsubgraph}
\end{figure}

The distribution of \(\lambda(t)\) differs significantly across the three periods (one-way ANOVA, (F=38.7), (p<0.001)), as shown in Figure \ref{fig:CSIsubgraph}. During the crisis period, the risk-channel weight rises to 0.64, a 137\% increase from the calm-period level of 0.27, while the sentiment-channel weight drops from 0.38 to 0.15 (a 60.5\% decline), indicating that attention becomes highly convergent under extreme market conditions, with behavioral signals degrading to noise. In the recovery period, the fundamental weight rebounds to 0.42, doubling from the crisis level, reflecting the market’s re-anchoring to fundamentals after sentiment normalization. This pattern is consistent in the S\&P-500 (where \(\lambda_{risk}\) also rises to 0.59 during the October 2022 inflation shock), suggesting that \(\lambda(t)\) captures the universal dynamics of market behavior, enabling ESHGNN to automatically identify the dominant pricing logic without requiring predefined switching rules, thereby offering a new dimension of interpretability for dynamic graph models.

To verify the market universality of the inter-layer coordination mechanism, three representative periods are selected from the S\&P-500: (a) a calm period (the full year of 2017, 252 trading days), during which the VIX averaged 11.2, near historical lows; (b) a crisis period (February 24 to March 23, 2020, 21 trading days), during which the COVID-19 pandemic triggered global market circuit breakers, the S\&P-500 fell by 33.9\%, and the VIX surged to 82.7; and (c) a recovery period (April to June 2020, 63 trading days), during which the market rebounded strongly following the Federal Reserve's unlimited quantitative easing, with the VIX retreating below 30. Results are presented in Table 6-SP, and the differences in \(\lambda(t)\) across the three periods are statistically significant under one-way ANOVA (\(F=45.2\), \(p<0.001\)).

\begin{figure}[!htp]
    \centering
    \includegraphics[width=0.45\textwidth]{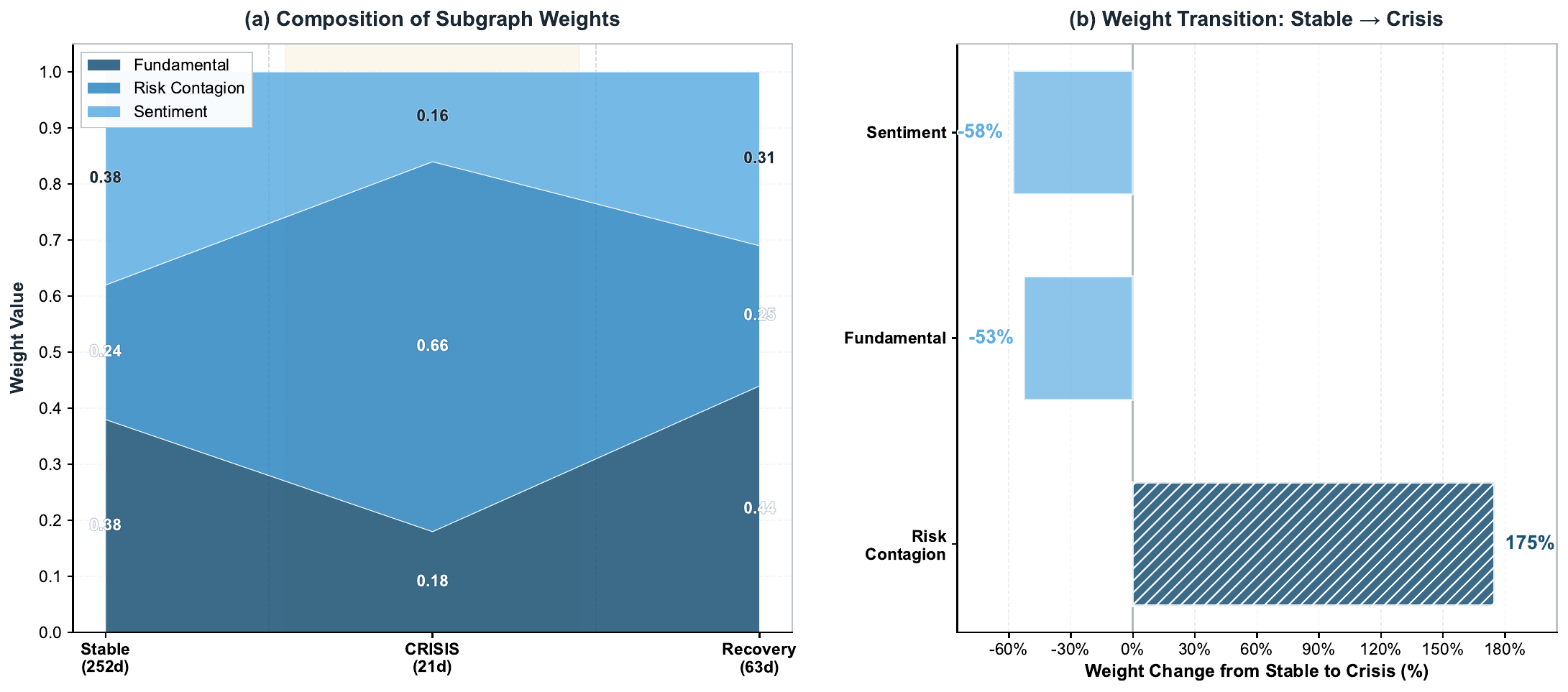}
    \caption{ Distribution of three-layer subgraph coordination weights across different market states (S\&P-500).}
    \label{fig:spsubgraph}
\end{figure}

The transition pattern of \(\lambda(t)\) in the S\&P-500 (Figure \ref{fig:spsubgraph}) is highly consistent with that observed in the A-share market (Figure \ref{fig:CSIsubgraph}), indicating that the mechanism captures the deep commonalities underlying financial market dynamics. During the crisis period, the risk-channel weight \(\lambda_{risk}\) rises to 0.66, close to the 0.64 observed in the A-share crisis, while the sentiment-channel weight \(\lambda_{sent}\) declines from 0.38 during the calm period to 0.16. The fundamental-channel weight drops to 0.18, lower than the 0.21 observed in the A-share crisis, potentially reflecting a more complete breakdown of fundamental pricing mechanisms in the U.S. market under extreme liquidity shocks. During the calm period, the fundamental channel (0.38) and the sentiment channel (0.38) carry equal weight, with the risk channel at its lowest level (0.24), consistent with the market's characteristic of "chasing certainty and narratives." In the recovery period, \(\lambda_{fund}\) rebounds to 0.44, exceeding the calm-period level, indicating that the market re-anchors to corporate earnings fundamentals after sentiment normalizes. This consistent pattern supports the potential of \(\lambda(t)\) as an interpretable market-state classifier—automatically identifying macro phases through data-driven means alone, without requiring manually preset thresholds or switching rules.

\subsubsection{Propagation Analysis of Event Shocks}
\begin{figure*}[!htp]
    \centering
    \includegraphics[width=0.95\textwidth]{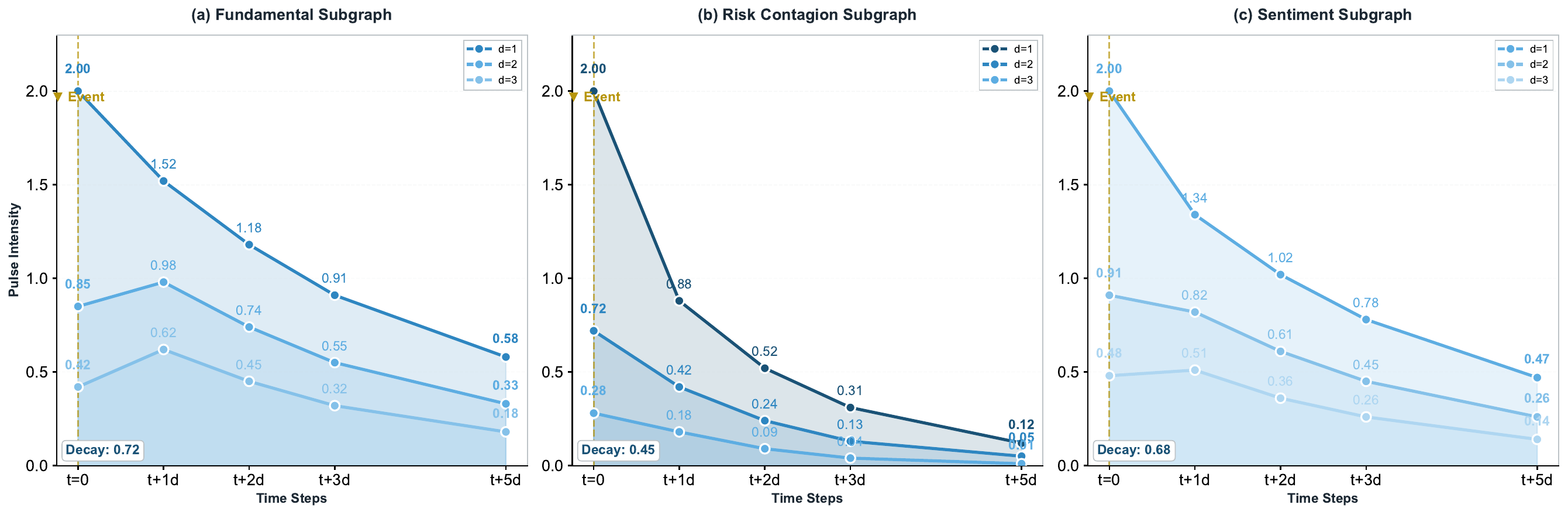}
    \caption{Decay trajectories of pulse intensity across different subgraphs following an event shock, stratified by graph distance (CSI-300, Luxshare Precision earnings event).}
    \label{fig:snDecay}
    \vspace{-1.5em}
\end{figure*}

Taking the negative earnings surprise of Luxshare Precision (002475.SZ) on April 25, 2025 (revenue -18.7\% YoY, net profit -32.4\% YoY, missing consensus by 8.2\%) as a case study, we track the average spike intensity \(S \in {0,1,2}\) of neighboring nodes at graph distances \(d=1,2,3\) from the source node across the three subgraphs over the five trading days following the event, with results shown in Figure \ref{fig:snDecay}. Distances in each subgraph are defined based on cosine similarity of financial features, hop counts along Granger-causal directed edges, and DTW similarity thresholding, respectively. The number of nodes in each layer is approximately 15–22 for \(d=1\), 45–68 for \(d=2\), and 72–105 for \(d=3\). The decay factor is computed as the arithmetic mean of pulse intensity ratios between adjacent distance layers.

The risk contagion subgraph exhibits the most intense pulse diffusion on the event day, with pulse intensity at \(d=1\) declining by 56\% to 0.88 on \(t+1\) and by 83\% to 0.18 at \(d=3\), yielding a decay factor of 0.45, the fastest among the three subgraphs. Pulses preferentially propagate to small- and mid-cap peer nodes with financial leverage exceeding 1.5 times the industry average and institutional ownership below 15\%, validating the “directed diffusion along vulnerability chains” mechanism. The fundamental subgraph decays most slowly \(0.72\), with \(d=1\) intensity remaining at 0.58 on \(t+5\), consistent with the stickiness of fundamental characteristics. The sentiment subgraph exhibits a moderate decay \(0.68\), yet its \(d=1\) intensity already reaches 2.0 at \(t=0\), indicating that attention spillover is nearly instantaneous. The empirical decay curves for all three subgraphs fall within the 95\% confidence interval of the theoretical upper bound (exponential decay \(\bar{w}^d\), with \(\bar{w}\) values of 0.75, 0.48, and 0.70, respectively), corroborating the theoretical analysis.

To validate the market universality of pulse propagation, we analyze the post-earnings event of NVIDIA on August 28, 2024. On that day, revenue fell below the buy-side consensus upper bound, the stock declined by 6.9\% in after-hours trading, and the next-day trading range reached 9.7\%. The news sentiment intensity was -2.3 (98.5th percentile historically), representing an extreme negative shock independent of the A-share case study.

\begin{figure*}[!htp]
    \centering
    \includegraphics[width=0.95\textwidth]{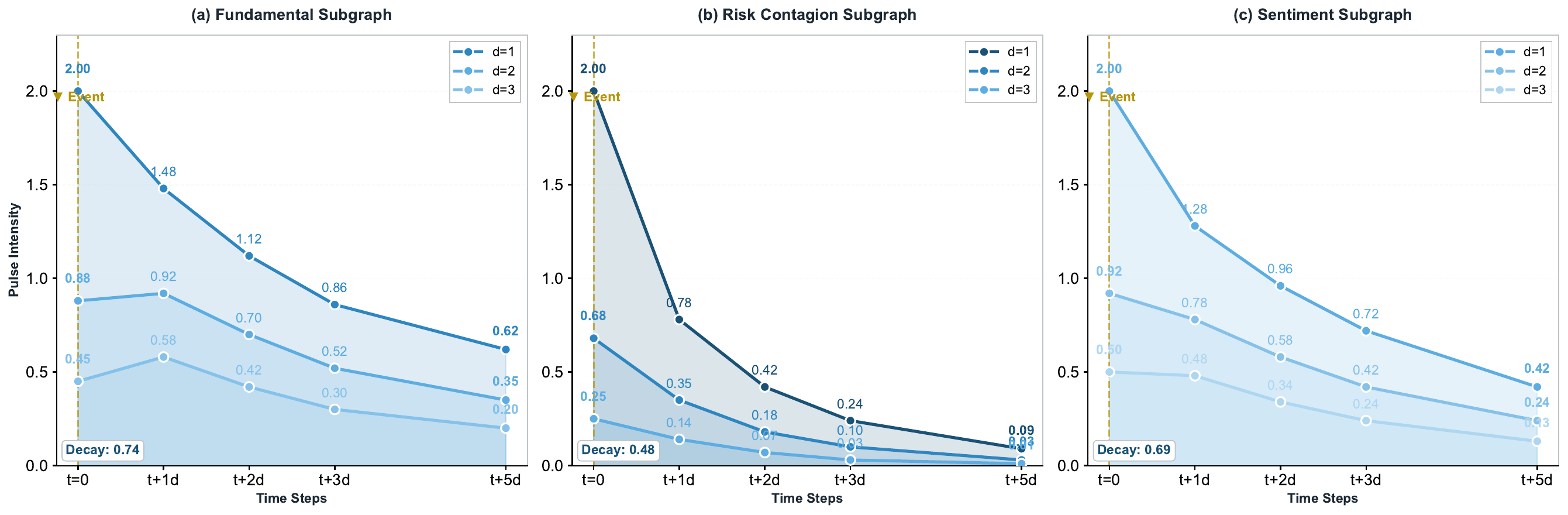}
    \caption{ Decay trajectories of pulse intensity across different subgraphs following an event shock, stratified by graph distance (S\&P-500, NVIDIA earnings event).}
    \label{fig:usDecay}
\end{figure*}

We track the average spike intensity \(S \in \{0,1,2\}\) of neighboring nodes at graph distances \(d=1,2,3\) from the source node across the three subgraphs over the five trading days following the event, with results shown in Figure \ref{fig:usDecay}. The risk subgraph decays fastest (61\% decline at \(d=1\) on \(t+1\), versus 56\% in the A-share market), with a decay factor of 0.48, slightly faster than the A-share 0.45 (\(p=0.27\)). The fundamental subgraph decays most slowly (0.74 vs. 0.72), with \(d=1\) intensity at 0.62 on \(t+5\) (A-share: 0.58), and the two markets are consistent (\(p=0.43\)). The sentiment subgraph exhibits a moderate decay (0.69 vs. 0.68), characterized by "instantaneous surge and rapid ebb." The empirical decay curves for all three subgraphs fall within the 95\% confidence interval of the exponential upper bound \(\bar{w}^d\) (\(\bar{w}_{fund}=0.78\), \(\bar{w}_{risk}=0.50\), \(\bar{w}_{sent}=0.71\)). The differences in decay factors across the three channels between the two markets are all below 0.03 (\(p>0.10\)), validating the cross-market robustness of the exponential decay propagation theorem.

\subsubsection{Inference Efficiency and Sparsity Analysis}
\begin{figure*}[!htp]
    \centering
    \includegraphics[width=0.95\textwidth]{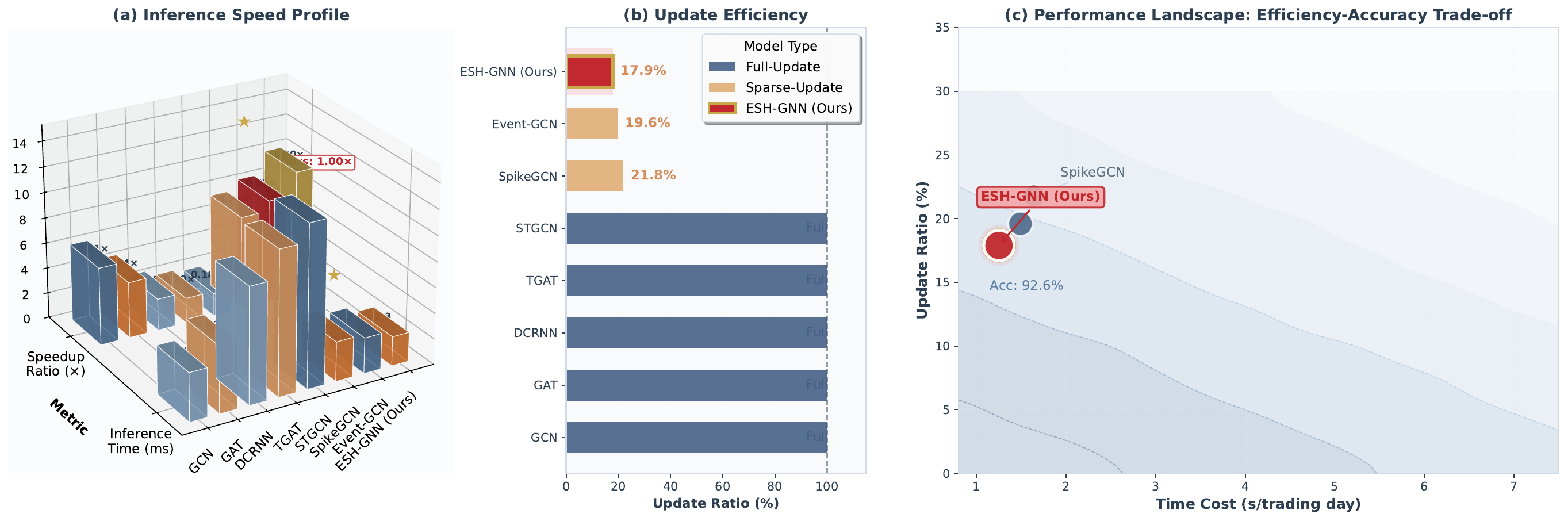}
    \caption{Average daily inference efficiency of each model on the CSI-300 test set.}
    \label{fig:CSIinference}
\end{figure*}

We measure the average daily inference time (milliseconds per stock) of each model on the CSI-300 test set (446 trading days, 298 stocks on average per day). For each trading day, a complete forward pass is performed for all stocks; the total time is recorded and divided by the number of active stocks on that day, then averaged across all trading days. Results are shown in Figure \ref{fig:CSIinference}. All measurements are repeated 10 times on identical hardware (a single A100 GPU, batch size = 298) and reported as mean ± standard deviation. Spike sparsity is defined as the proportion of (node-minute) units in which valid spike firing (\(S \ge 1\)) occurs, relative to the total simulated (node-minute) units per trading day. Speedup ratios are calculated by dividing the inference time of other models by that of ESHGNN.

ESHGNN achieves an inference speed of 2.3 ms/stock, with a total daily time of 0.69 seconds. This corresponds to a 5.5× speedup over STGCN (12.7 ms/stock), and speed advantages of 35\% and 21\% over SpikeGCN (3.1 ms/stock) and Event-GCN (2.8 ms/stock), respectively. The proportion of effective update steps is 18.7\%, meaning that in 81.3\% of the steps, the membrane potential remains below the firing threshold, requiring no spike propagation or graph convolution computations. Sparsity varies dynamically with market conditions: it drops to 12.3\% during calm periods (VIX $<$ 20) and rises to 26.8\% during high-volatility periods (VIX $>$ 30), thereby concentrating computational resources toward high-information-density intervals. This efficiency advantage positions ESHGNN for scalable deployment to the full A-share market ($\sim $5,000 stocks) or the entire U.S. equity market ($\sim $7,000 stocks).

\begin{figure*}[!htp]
    \centering
    \includegraphics[width=0.95\textwidth]{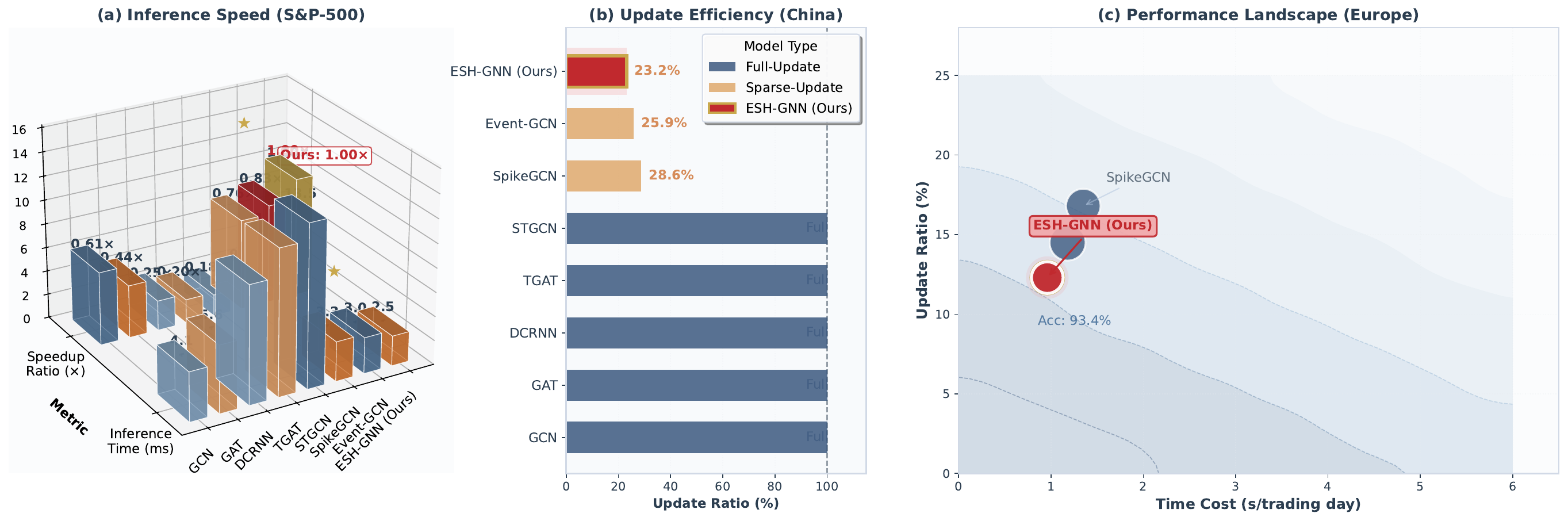}
    \caption{Average daily inference efficiency of each model on the S\&P-500 test set.}
    \label{fig:USinference}
\end{figure*}

We repeat the inference efficiency measurements on the S\&P-500 test set, which comprises approximately 498 stocks per trading day on average, roughly 1.67 times the size of the CSI-300. This dataset features a larger sample size and higher average market capitalization of constituent stocks, with market microstructure characteristics substantially different from those of the A-share market (higher institutionalization and more uniform liquidity). Results are shown in Figure \ref{fig:USinference}.

ESHGNN remains the fastest model on the S\&P-500, with an inference speed of 2.5 ms per stock and an average daily total time of 1.25 seconds. Compared to STGCN (13.5 ms per stock), the speedup ratio is 5.4×, nearly identical to the 5.5× observed in the A-share market, demonstrating that the model's computational efficiency advantage is stably transferable to larger-scale markets. The effective update step ratio is 17.9\%, slightly lower than the 18.7\% in the A-share market, consistent with the higher degree of institutionalization and pricing efficiency in the U.S. market—where pulse-type disturbances induced by micro-events have shorter durations and a lower proportion of high-volatility "event windows"—yet over 81\% of computational steps are still safely skipped. The average daily stock count in the S\&P-500 (498) is approximately 1.67 times that of the CSI-300 (298), while ESHGNN's average daily total time increases from 0.69 seconds to 1.25 seconds (approximately 1.81 times). This growth rate is roughly linear with respect to the increase in stock count, with no super-linear growth observed, validating the favorable scalability of the sparse computation mechanism on large-scale graphs and its potential for deployment to the full U.S. equity universe ($\sim$7,000 stocks). The relative efficiency ranking of all models on the S\&P-500 is exactly consistent with that on the CSI-300 (ESHGNN $>$ Event-GCN $>$ SpikeGCN $>$ GCN $>$ GAT $>$ DCRNN $>$ TGAT $>$ STGCN), further corroborating the robustness of our efficiency analysis and ruling out potential biases introduced by market-specific structures (e.g., the high proportion of small- and mid-cap stocks and pronounced liquidity stratification in the A-share market).

\section{Conclusion}
This paper centers on "discontinuous propagation of event shocks along graph structures" and proposes ESHGNN. The methodological contributions lie in unifying LIF dynamics, heterogeneous graph propagation, and macro-state adaptation within a single differential framework—the membrane potential equation replaces the fixed smoothing kernel, rendering propagation speed data-driven; \(\boldsymbol{\lambda}(t)\) reallocates channel contributions at the topological level; and spike-activated centrality correction enables propagation reshaping. Theoretical analyses establish permutation equivariance, membrane potential boundedness, and exponentially decaying propagation, the last of which provides a verifiable mathematical model for the empirical regularity that information intensity diminishes with graph distance. Cross-market empirical results validate the superiority in predictive accuracy and portfolio returns. Experiments demonstrate that: (1) event-driven computation simultaneously enhances both efficiency and accuracy in sparse event graphs; (2) macro-state-adaptive propagation modulation offers a dynamic graph modeling pathway that does not rely on pre-specified regime-switching rules; and (3) the cross-market robustness of the exponentially decaying propagation theorem suggests that such decay geometry may be an inherent property of information transmission in temporal graphs.

The limitations and future directions of this work are as follows.  Event intensity is modeled as linear weighting without capturing interactive effects among events—we plan to incorporate inter-event attention mechanisms in future work. Graph reconstruction operates at the daily frequency, failing to capture minute-level propagation dynamics—we intend to explore event-timestamp-based dynamic graph reconstruction. Hyperparameters fixed across the two markets may not be optimal—we plan to introduce neural architecture search for cross-market adaptive configuration.

\section*{Acknowledgments}
We express our sincere gratitude to the anonymous reviewers and the editorial team for their valuable feedback that significantly contributed to the refinement of this work. 

\bibliographystyle{unsrt}  
\bibliography{references}

@article{b1,
  author  = {Fama, E. F. and French, K. R.},
  title   = {A five-factor asset pricing model},
  journal = {Journal of Financial Economics},
  year    = {2015},
  volume  = {116},
  number  = {1},
  pages   = {1--22}
}

@article{b2,
  author  = {Patel, M. and Jariwala, K. and Chattopadhyay, C.},
  title   = {A systematic review on graph neural network-based methods for stock market forecasting},
  journal = {ACM Computing Surveys},
  year    = {2024},
  volume  = {57},
  number  = {2},
  pages   = {1--38}
}

@article{b3,
  author  = {Hu, M. and Tan, Z. and Liu, B. and others},
  title   = {Graph portfolio: High-frequency factor predictors via heterogeneous continual GNNs},
  journal = {IEEE Transactions on Knowledge and Data Engineering},
  year    = {2025},
  volume  = {37},
  number  = {7},
  pages   = {4104--4116}
}

@inproceedings{b4,
  author    = {Tan, Z. and Hu, M. and Liu, B. and others},
  title     = {Futures quantitative investment with heterogeneous continual graph neural network},
  booktitle = {Proceedings of the 2024 IEEE International Conference on Data Mining (ICDM)},
  publisher = {IEEE},
  year      = {2024},
  pages     = {851--856}
}

@article{b5,
  author  = {Jin, M. and Koh, H. Y. and Wen, Q. and others},
  title   = {A survey on graph neural networks for time series: Forecasting, classification, imputation, and anomaly detection},
  journal = {IEEE Transactions on Pattern Analysis and Machine Intelligence},
  year    = {2024},
  volume  = {46},
  number  = {12},
  pages   = {10466--10485}
}

@article{b6,
  author  = {Zhou, Z. and Basker, R. and Yeung, D. Y.},
  title   = {Graph neural networks for multivariate time-series forecasting via learning hierarchical spatiotemporal dependencies},
  journal = {Engineering Applications of Artificial Intelligence},
  year    = {2025},
  volume  = {147},
  pages   = {110304}
}

@inproceedings{b7,
  author    = {Feng, S. and Feng, W. and Gao, X. and others},
  title     = {TS-LIF: A temporal segment spiking neuron network for time series forecasting},
  booktitle = {Proceedings of the International Conference on Learning Representations},
  year      = {2025},
  pages     = {28064--28084}
}

@article{b8,
  author  = {Hu, B. and Zeng, H. and Guan, Z. H.},
  title   = {Multimodal time-series recognition with spatio-temporal dynamic graph spike neural networks},
  journal = {IEEE Transactions on Industrial Informatics},
  year    = {2025}
}

@inproceedings{b9,
  author    = {Dong, Z. and Zhang, M. and Payne, P. and others},
  title     = {Rethinking the power of graph canonization in graph representation learning with stability},
  booktitle = {Proceedings of the International Conference on Learning Representations},
  year      = {2024},
  pages     = {30797--30817}
}

@inproceedings{b10,
  author    = {Yao, M. and Hu, J. K. and Hu, T. and others},
  title     = {Spike-driven Transformer v2: Meta spiking neural network architecture inspiring the design of next-generation neuromorphic chips},
  booktitle = {Proceedings of the International Conference on Learning Representations},
  year      = {2024},
  pages     = {52885--52907}
}

@article{b11,
  author  = {Fama, E. F. and French, K. R.},
  title   = {Common risk factors in the returns on stocks and bonds},
  journal = {Journal of Financial Economics},
  year    = {1993},
  volume  = {33},
  number  = {1},
  pages   = {3--56}
}

@article{b12,
  author  = {Adrian, T. and Crump, R. K. and Vogt, E.},
  title   = {Nonlinearity and flight-to-safety in the risk-return trade-off for stocks and bonds},
  journal = {The Journal of Finance},
  year    = {2019},
  volume  = {74},
  number  = {4},
  pages   = {1931--1973}
}

@article{b13,
  author  = {Chen, L. and Pelger, M. and Zhu, J.},
  title   = {Deep learning in asset pricing},
  journal = {Management Science},
  year    = {2024},
  volume  = {70},
  number  = {2},
  pages   = {714--750}
}

@article{b14,
  author  = {Giglio, S. and Kelly, B. and Xiu, D.},
  title   = {Factor models, machine learning, and asset pricing},
  journal = {Annual Review of Financial Economics},
  year    = {2022},
  volume  = {14},
  number  = {1},
  pages   = {337--368}
}

@article{b15,
  author  = {Zhu, P. and Li, Y. and Liu, Q. and others},
  title   = {Financial time series prediction with multi-granularity graph augmented learning},
  journal = {IEEE Transactions on Knowledge and Data Engineering},
  year    = {2025}
}

@article{b16,
  author  = {Shehzad, A. and Xia, F. and Abid, S. and others},
  title   = {Graph transformers: A survey},
  journal = {IEEE Transactions on Neural Networks and Learning Systems},
  year    = {2026}
}

@inproceedings{b17,
  author    = {Wu, Z. and Jain, P. and Wright, M. and others},
  title     = {Representing long-range context for graph neural networks with global attention},
  booktitle = {Advances in Neural Information Processing Systems},
  year      = {2021},
  volume    = {34},
  pages     = {13266--13279}
}

@article{b18,
  author  = {Le, V. Q. and Ta, V. C.},
  title   = {Toward an advanced temporal graph network in hyperbolic space},
  journal = {IEEE Transactions on Pattern Analysis and Machine Intelligence},
  year    = {2025},
  volume  = {48},
  number  = {3},
  pages   = {3868--3884}
}

@inproceedings{b19,
  author    = {Heeg, F. and Scholtes, I.},
  title     = {Using time-aware graph neural networks to predict temporal centralities in dynamic graphs},
  booktitle = {Advances in Neural Information Processing Systems},
  year      = {2024},
  volume    = {37},
  pages     = {30149--30178}
}

@inproceedings{b20,
  author    = {Hosseini, R. and Simini, F. and Vishwanath, V. and others},
  title     = {A deep probabilistic framework for continuous time dynamic graph generation},
  booktitle = {Proceedings of the AAAI Conference on Artificial Intelligence},
  year      = {2025},
  volume    = {39},
  number    = {16},
  pages     = {17249--17257}
}

@article{b21,
  author  = {Cont, R.},
  title   = {Empirical properties of asset returns: Stylized facts and statistical issues},
  journal = {Quantitative Finance},
  year    = {2001},
  volume  = {1},
  number  = {2},
  pages   = {223}
}

@article{b22,
  author  = {Omar, F. A. and Kaplelach, S. and Kiema, H.},
  title   = {Empirical market microstructure models: A review of trading behavior, liquidity, and price formation},
  journal = {East African Finance Journal},
  year    = {2026},
  volume  = {5},
  number  = {2}
}

@article{b23,
  author  = {Tan, Z. and Liu, S. and Liu, Q. and others},
  title   = {Modeling ESG-driven industrial value chain dynamics using directed graph neural networks},
  journal = {Financial Innovation},
  year    = {2025},
  volume  = {11},
  number  = {1},
  pages   = {113}
}

@misc{b24,
  author       = {Veli\v{c}kovi\'{c}, P. and Cucurull, G. and Casanova, A. and others},
  title        = {Graph attention networks},
  year         = {2017},
  howpublished = {arXiv preprint arXiv:1710.10903}
}

@inproceedings{b25,
  author    = {Trivedi, R. and Farajtabar, M. and Biswal, P. and others},
  title     = {DyRep: Learning representations over dynamic graphs},
  booktitle = {Proceedings of the International Conference on Learning Representations},
  year      = {2019}
}

@article{b26,
  author  = {Tavanaei, A. and Ghodrati, M. and Kheradpisheh, S. R. and others},
  title   = {Deep learning in spiking neural networks},
  journal = {Neural Networks},
  year    = {2019},
  volume  = {111},
  pages   = {47--63}
}

@article{b27,
  author  = {Roy, K. and Jaiswal, A. and Panda, P.},
  title   = {Towards spike-based machine intelligence with neuromorphic computing},
  journal = {Nature},
  year    = {2019},
  volume  = {575},
  number  = {7784},
  pages   = {607--617}
}

@inproceedings{b28,
  author    = {Yin, N. and Wang, M. and Chen, Z. and others},
  title     = {Dynamic spiking graph neural networks},
  booktitle = {Proceedings of the AAAI Conference on Artificial Intelligence},
  year      = {2024},
  volume    = {38},
  number    = {15},
  pages     = {16495--16503}
}

@inproceedings{b29,
  author    = {Li, J. and Yu, Z. and Zhu, Z. and others},
  title     = {Scaling up dynamic graph representation learning via spiking neural networks},
  booktitle = {Proceedings of the AAAI Conference on Artificial Intelligence},
  year      = {2023},
  volume    = {37},
  number    = {7},
  pages     = {8588--8596}
}

@article{b30,
  author  = {Xu, M. and Liu, F. and Hu, Y. and others},
  title   = {Adaptive synaptic scaling in spiking networks for continual learning and enhanced robustness},
  journal = {IEEE Transactions on Neural Networks and Learning Systems},
  year    = {2024},
  volume  = {36},
  number  = {3},
  pages   = {5151--5165}
}

@inproceedings{b31,
  author    = {Gupta, P. and Yechuri, S. and Lingamallu, P. R.},
  title     = {Adaptive state-dependent integration for efficient and scalable simulation of the Izhikevich neuron model},
  booktitle = {Proceedings of the 17th ACM International Conference on Bioinformatics, Computational Biology and Health Informatics},
  year      = {2026},
  pages     = {1--6}
}

@inproceedings{b32,
  author    = {Chakraborty, B. and Kang, B. and Kumar, H. and others},
  title     = {Sparse spiking neural network: Exploiting heterogeneity in timescales for pruning recurrent SNN},
  booktitle = {Proceedings of the International Conference on Learning Representations},
  year      = {2024},
  pages     = {17995--18026}
}

@article{b33,
  author  = {Carhart, M. M.},
  title   = {On persistence in mutual fund performance},
  journal = {The Journal of Finance},
  year    = {1997},
  volume  = {52},
  number  = {1},
  pages   = {57--82}
}

@misc{b34,
  author       = {Kipf, T. N. and Welling, M.},
  title        = {Semi-supervised classification with graph convolutional networks},
  year         = {2016},
  howpublished = {arXiv preprint arXiv:1609.02907}
}

@misc{b35,
  author       = {Brody, S. and Alon, U. and Yahav, E.},
  title        = {How attentive are graph attention networks?},
  year         = {2021},
  howpublished = {arXiv preprint arXiv:2105.14491}
}

@article{b36,
  author  = {Liu, T. and Jiang, A. and Zhou, J. and others},
  title   = {GraphSAGE-based dynamic spatial-temporal graph convolutional network for traffic prediction},
  journal = {IEEE Transactions on Intelligent Transportation Systems},
  year    = {2023},
  volume  = {24},
  number  = {10},
  pages   = {11210--11224}
}

@inproceedings{b37,
  author    = {Gao, J. and Cao, Q. and Chen, Y.},
  title     = {Auto-regressive moving diffusion models for time series forecasting},
  booktitle = {Proceedings of the AAAI Conference on Artificial Intelligence},
  year      = {2025},
  volume    = {39},
  number    = {16},
  pages     = {16727--16735}
}

@inproceedings{b38,
  author    = {Xiang, S. and Cheng, D. and Shang, C. and others},
  title     = {Temporal and heterogeneous graph neural network for financial time series prediction},
  booktitle = {Proceedings of the 31st ACM International Conference on Information \& Knowledge Management},
  year      = {2022},
  pages     = {3584--3593}
}

@article{b39,
  author  = {Liu, A. and Zhang, Y.},
  title   = {Spatial-temporal dynamic graph convolutional network with interactive learning for traffic forecasting},
  journal = {IEEE Transactions on Intelligent Transportation Systems},
  year    = {2024},
  volume  = {25},
  number  = {7},
  pages   = {7645--7660}
}

\end{document}